%% file: main.tex
\documentclass[twoside]{article}
\usepackage[preprint]{aistats2027}
\usepackage{amsmath,amssymb,amsthm,booktabs,float,graphicx}
\usepackage[authoryear,round]{natbib}
\usepackage{url}
\newtheorem{theorem}{Theorem}
\newtheorem{lemma}[theorem]{Lemma}
\newtheorem{proposition}{Proposition}

\newcommand{\E}{\mathbb E}
\newcommand{\Pcal}{\mathcal P}
\newcommand{\TV}{\operatorname{TV}}

\begin{document}
\twocolumn[
\aistatstitle{Statistical Limits and Adaptive Estimation of pass@$N$}
\aistatsauthor{Jiahao Zhang, Xinling Wen, and Yu Chen}
\aistatsaddress{\shortstack{Zhengzhou University of Aeronautics\\[3pt]
\texttt{marchematics@gmail.com} \quad
\texttt{wenxinling@zua.edu.cn} \quad
\texttt{chenyu@zua.edu.cn}}}
]

\begin{abstract}
Estimating pass@$N$, the chance of success within $N$ attempts, from shorter runs requires learning rare success from limited observations. We study success counts from repeated binary measurements on units with unknown success probabilities. Over unrestricted distributions of these probabilities, we characterize the smallest worst-case expected error jointly in horizon, depth, and unit count. Consistent estimation is possible exactly when the horizon grows more slowly than both squared depth and depth times the logarithm of the unit count. The first scale governs what the count distribution reveals; the second governs recovery from finitely many sampled counts. A polynomial count-score estimator attains this condition and matches population risk lower bounds in exponential order. The same consistency condition holds for fixed collections and adaptive sampling under unit and depth caps. For revisitable benchmarks, we give intervals valid throughout adaptive sampling and stopping and compare taskwise inference with direct scalar scoring. Known-parameter experiments examine the resource constraints and bias--variance tradeoff; model evaluations illustrate precision across task distributions.
\end{abstract}

\section{Introduction}

Repeated failures can conceal rare success. Each unit, such as a task attempted by a generative model, has an unknown success probability. A unit with success probability one in a thousand fails all sixteen trials with probability above $98\%$, yet succeeds within a thousand trials with probability about $63\%$. We observe the success count from $B$ trials on each of $m$ units and seek the average failure probability over $N$ future trials. Its complement is pass@$N$. Collecting more units and increasing their observation depth are two ways to spend an evaluation budget. Their statistical value depends on how far beyond the observations we predict.

Our main result determines the joint sampling cost of this extrapolation. The minimax error, the smallest worst-case expected absolute error, vanishes exactly when $N=o(\min\{B^2,B\log m\})$ as the horizon and unit count grow. Theorem~\ref{thm:horizon} covers populations, fixed collections of units, and adaptive sampling under the same unit and depth caps. Depth determines what the count distribution reveals; the unit count determines whether it can be recovered accurately enough. Increasing the number of units is an expensive substitute for deeper observations. At $N=1000$ and $B=64$, the numerically computed range of targets compatible with the exact count law is narrower than $.0043$. With only $m=128$ units, an exact population pair gives expected-error lower bound $.1340$. A nearly determined target can still require far more observations to estimate.

Direct pass@$N$ estimation uses success counts when the observed depth reaches the target horizon \citep{chen2021}. Power-law analyses describe aggregate success curves \citep{brown2024,schaeffer2025}; forecasts extrapolate by fitting a distribution of task success probabilities \citep{kazdan2025}. The fitted rare-success probabilities then determine long-run predictions. Fixed-depth identification analyses characterize target values compatible with a known count distribution and give finite-sample confidence constructions \citep{anonymous2026,singh2026}. Our result determines statistical recovery from finitely many sampled counts as depth, unit count, and horizon grow together. This joint condition connects the information retained at a given depth to the number of units needed to use it.

The attaining estimator averages polynomial scores of the observed counts. Approximation supplies the depth scale, and bounding the coefficients applied to random success counts supplies the finite-unit cost. Degree balances approximation bias against sampling variation. Optimal recovery and functional-estimation duality relate approximation to statistical risk \citep{donoho1994,polyanskiy2026,wuyang2020}; monomial approximation controls the required degree \citep{newman1976,paturi1992}, and unseen-species prediction studies extrapolation from limited observations \citep{orlitsky2016}. For the binomial counts studied here, matching lower bounds and the coefficient growth of the estimator determine the joint consistency condition and the population exponential risk order. The estimator uses pooled counts without fitting the latent distribution or accurately estimating each unit's probability.

The depth constraint also guides evaluation on a fixed benchmark. Its named units remain the same while further measurements increase their depths. We give intervals valid throughout adaptive sampling and stopping, and compare taskwise inference with direct scores for the same average. Taskwise inference retains shallow observations and supports targeted revisits. Direct scoring samples complete success-or-failure episodes. Precision objectives govern measurement design in sequential and restricted mean estimation \citep{lau2026,deep2026,tamas2024}; here they act on a nonlinear function of each unit's unknown probability. Known-parameter experiments examine the joint resource condition, the estimator's bias--variance tradeoff, and the allocation objectives. Model evaluation illustrates how the value of further measurements changes across task distributions.

\section{Statistical model}\label{sec:setup}

Let $F$ be an unrestricted probability measure on $[0,1]$. For $i=1,\ldots,m$, independently sampled units have latent probabilities $p_i\overset{\mathrm{iid}}\sim F$; conditional on $p_i$, unit $i$ supplies $B$ independent Bernoulli$(p_i)$ measurements. We call $B$ the sampling \emph{depth} and retain their success count $C_i\in\{0,\ldots,B\}$. The observable law is the binomial mixture
\begin{equation}
q_c(F)=\int \binom{B}{c}p^c(1-p)^{B-c}\,dF(p),\quad c=0,\ldots,B.
\label{eq:count}
\end{equation}
The target failure probability and pass@$N$ are
\begin{align}
R_N(F)&=\int (1-p)^N\,dF(p),\nonumber\\
\Pass@N&=1-R_N(F).
\label{eq:target}
\end{align}
All interval widths are identical on the failure and pass scales. The population experiment samples units at random. In the fixed-design experiment, a labeled collection of $T$ units instead has an unknown, nonrandom probability vector $(p_1,\ldots,p_T)$, and the target is
\begin{equation}
R_N^{\mathrm{fix}}=\frac1T\sum_{i=1}^T(1-p_i)^N.
\label{eq:fixed}
\end{equation}
Population sampling targets a new randomly sampled unit. A \emph{fixed bank} instead consists of $m$ named units, each observed to depth at most $B$; its target is \eqref{eq:fixed} with $T=m$. A \emph{sequential benchmark} keeps its $T$ named units fixed and allows their depths to grow. The two fixed-unit regimes share the same functional and differ in their measurement constraints (Table~\ref{tab:regimes}). Both retain independent Bernoulli measurements under a fixed generation rule.

\begin{table}[t]
\caption{Observation regimes. The fixed bank uses $T=m$; the sequential benchmark increases depth on the same $T$ units.}
\label{tab:regimes}
\centering\scriptsize
\setlength{\tabcolsep}{3pt}
\begin{tabular}{llll}
\toprule
Regime & Units & Depth & Target\\
\midrule
Population & iid from $F$ & capped at $B$ & $R_N(F)$\\
Fixed bank & named $m$ & capped at $B$ & $R_N^{\rm fix}$\\
Sequential & named $T$ & can grow & $R_N^{\rm fix}$\\
\bottomrule
\end{tabular}
\end{table}

\section{Population estimation}\label{sec:theory}

\subsection{Identifiability}

Suppose first that unlimited units reveal the distribution of success counts exactly. This isolates the uncertainty caused by limited depth. We determine the largest difference between target values among populations with the same count distribution.

Let $\Pcal_B$ be the polynomials of degree at most $B$. A continuous unit score $\phi:[0,1]\to\mathbb R$ has population mean $\Theta_\phi(F)=\int\phi\,dF$. The pass@$N$ failure score is $g_N(p)=(1-p)^N$. Write
\begin{equation}
E_B(\phi)=\inf_{P\in\Pcal_B}\|\phi-P\|_{\infty,[0,1]}.
\label{eq:best}
\end{equation}
For an observable count law $q$, let $I_{B,\phi}(q)$ collect the values of $\Theta_\phi(F)$ over all populations $F$ that produce $q$. Its width is the uncertainty left by knowing $q$ exactly. Polynomial approximation and Bernstein representations follow classical approximation theory \citep{trefethen2019,devore1993}.

\begin{theorem}[Identification width]\label{thm:duality}
For every integer $B\geq0$ and continuous $\phi$,
\begin{equation}
\sup_{q\text{ feasible}}\operatorname{diam} I_{B,\phi}(q)=2E_B(\phi).
\label{eq:duality}
\end{equation}
If $E_B(\phi)>0$, two attaining populations can be supported together on at most $B+2$ points. They have the same distribution of every observed depth-$B$ count, while their target values differ by the right side of \eqref{eq:duality}.
\end{theorem}

The count probabilities determine the averages of $p,p^2,\ldots,p^B$, the polynomial moments of a truncated Hausdorff moment problem \citep{hausdorff1921}. They determine the mean of any degree-$B$ polynomial approximation. Its residual error bounds the disagreement between compatible populations, and an attaining pair makes this bound exact. For pass@$N$, the midpoint of the compatible range has global worst-case error $E_B(g_N)$ when $q$ is known. Appendix~\ref{app:identifiability} gives the construction.

An evaluator may switch among units and stop sampling some of them early. These choices leave the depth barrier intact. A \emph{transcript} records the selected units, observed outcomes, and stopping decision.
\begin{theorem}[Depth-limited adaptive sampling]\label{thm:adaptive-depth}
Fix $B\geq0$, continuous $\phi$, and $\alpha\in(0,1)$. An evaluator may create independent units from $F$, choose which unit to sample using past observations and independent private randomness, and stop at any time. Each unit receives at most $B$ outcomes. If two populations have the same depth-$B$ count law, every such evaluator has the same transcript distribution under both populations. An attaining pair can have target values separated by $2E_B(\phi)$. Any interval $C$ computed from the transcript with coverage at least $1-\alpha$ for every population therefore satisfies, for some pair of indistinguishable populations,
\begin{equation}
\Pr\{\operatorname{diam}(C)\geq2E_B(\phi)\}\geq1-2\alpha.
\label{eq:adaptive-width}
\end{equation}
\end{theorem}
The depth cap limits the information available under every allocation rule. A complete count can be randomly ordered into a binary string and revealed as the policy requests it. This reproduces every capped transcript without further knowledge of $F$. The same pair gives expected-error lower bound $E_B(\phi)$ for point estimates. Appendix~\ref{app:identifiability} proves the transcript reduction and interval bound.

The special form of $g_N$ makes \eqref{eq:duality} explicit up to simple analytic bounds. The square-root scale is consistent with classical approximation results for monomials and symmetric Boolean functions \citep{newman1976,paturi1992}. Set $W_{B,N}=2E_B(g_N)$, $d_N(u)=1-(1-u)^N$, and $X\sim\operatorname{Binomial}(2N,1/2)$; write $[x]_+=\max\{x,0\}$.

\begin{theorem}[Depth dependence]\label{thm:sqrt}
For integers $N\geq1$ and $0\leq B<N$,
\begin{align}
W_{B,N}&\geq\sup_{0<u\leq1}
\frac{[d_N(u)-2B^2u]_+}{1+B^2u},\label{eq:lower}\\
W_{B,N}&\leq2\Pr(|X-N|>B)
\leq4e^{-B^2/N}.\label{eq:upper}
\end{align}
The bounds may be truncated to $[0,1]$. Along any integer sequence $N\to\infty$ with $0\leq B<N$, $B=o(\sqrt N)$ implies $W_{B,N}\to1$, whereas $B/\sqrt N\to\infty$ implies $W_{B,N}\to0$.
\end{theorem}

Pooled counts can determine the population average while individual probabilities remain poorly known. Markov's derivative inequality gives the lower bound; a truncated shifted Chebyshev expansion gives the upper bound (Appendix~\ref{app:depth}). The square-root transition describes an exactly known count law. The next result determines the unit count needed to recover the target from sampled observations.

Appendix~\ref{app:identifiability} compares numerical identification widths with these bounds. The joint estimation result below also accounts for the error in learning the count law from finitely many units.

\subsection{Minimax estimation}

Extrapolation magnifies small errors in the count law, so a narrow compatible range need not yield an accurate estimate. Let $\mathcal R^{\rm pop}_{m,B,N}$ be the smallest worst-case expected absolute error from $m$ independent depth-$B$ counts. For a labeled bank of $m$ fixed units, define $\mathcal R^{\rm fix}_{m,B,N}$ for the average $m^{-1}\sum_i(1-p_i)^N$. Both optimize over estimators, allowing arbitrary mixing laws or fixed unit probabilities, respectively. The next theorem characterizes consistency for both targets from the observed counts.

\begin{theorem}[Minimax estimation risk]\label{thm:horizon}
Let $m,N\to\infty$ along any sequence of integers with $1\le B<N$, and put $H_{m,B}=\min\{B^2,B\log m\}$. For either $s\in\{\mathrm{pop},\mathrm{fix}\}$,
\begin{equation}
\mathcal R^s_{m,B,N}\to0\quad\Longleftrightarrow\quad N/H_{m,B}\to0.
\label{eq:horizon}
\end{equation}
If $N/H_{m,B}\to\infty$, then $\mathcal R^s_{m,B,N}\to1/2$. For the population risk, universal constants $c,C>0$ give, for all $m\ge2$ and $1\le B<N$,
\begin{equation}
c e^{-C H_{m,B}/N}\le\mathcal R^{\rm pop}_{m,B,N}
\le\min\{1/2,6e^{-H_{m,B}/(64N)}\}.
\label{eq:horizon-risk}
\end{equation}
The same minimax risks result when optimizing over policies with at most $m$ units and at most $B$ observations per unit. This comparison imposes no smaller total-attempt budget.
\end{theorem}

\begin{figure*}[t]
\centering
\includegraphics[width=\textwidth]{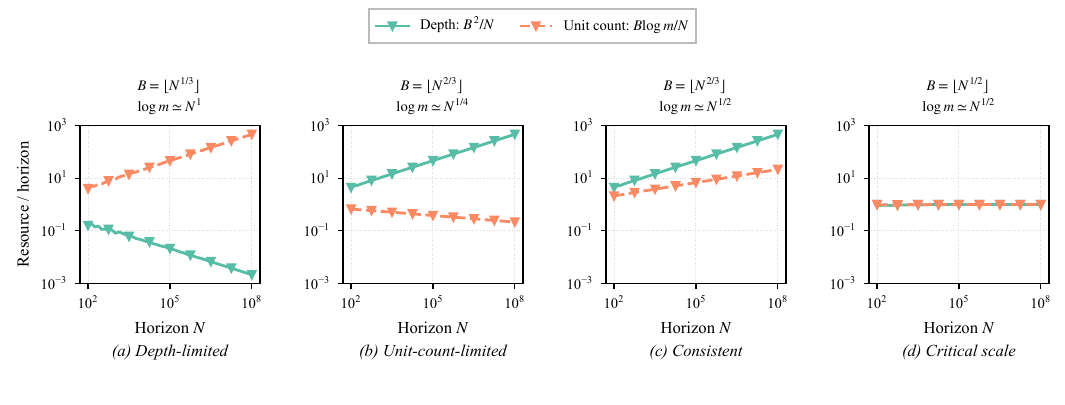}
\caption{The joint consistency condition along four growth paths. Curves show the depth ratio $B^2/N$ and unit-count ratio $B\log m/N$, with $m=\lceil\exp(N^\delta)\rceil$ for the indicated exponent $\delta$. In (a) depth is insufficient; in (b) unit count is insufficient despite increasing normalized depth; in (c) both ratios diverge; in (d) both remain bounded. The curves are analytic resource ratios, not empirical errors or finite-sample decision thresholds.}
\label{fig:joint}
\end{figure*}

Equivalently, consistency requires $B/\sqrt N\to\infty$ and $\log m/(N/B)\to\infty$. Increasing depth improves the information in each count; substituting more units for depth requires exponential growth on the scale $N/B$. Figure~\ref{fig:joint} separates the two constraints. If either resource ratio tends to zero, expected error tends to $1/2$; when both diverge, it tends to zero.

The unit-count condition is particularly restrictive when $m$ grows polynomially with the horizon. If $m=N^k$ for a fixed $k>0$, then $\log m=k\log N$, so consistency requires $B\log N/N\to\infty$. Depth must grow faster than $N/\log N$, which also satisfies the square-root requirement. At depth $N^{2/3}$, the exact count law determines the target asymptotically, while any fixed-power growth of the unit count still leaves worst-case expected error tending to $1/2$. When both ratios diverge, the attaining estimator makes approximation error and sampling variation vanish together.

The finite-sample cost is visible at $N=1000$, $B=64$, and $m=128$. The numerical identification width is below $.0043$, while an exactly checked pair of populations gives expected-error lower bound $.1340$. Increasing depth to 256 lowers the displayed witness bound to $.0079$; increasing the unit count to 10,000 gives $.0675$.

The lower bounds also admit finite, directly checked examples. Table~\ref{tab:horizon-witness} uses pairs of rationally supported populations at $N=1000$. Integer arithmetic verifies the target differences and count-law distances of these rational population pairs. For two count laws $q,q'$, their total variation is $\TV(q,q')=\tfrac12\sum_c|q_c-q'_c|$. Each pair has one-unit count-law total variation at most $1/(20m)$, so its $m$-unit laws differ by at most $.05$. Applying the two-point inequality gives the displayed expected-error lower bound. Any population interval with uniform $95\%$ coverage must, under at least one member of the pair, have width at least the target gap \mbox{with probability at least $.85$}.

\begin{table}[t]
\centering\small
\setlength{\tabcolsep}{3pt}
\caption{Exactly checked lower-bound witnesses for $N=1000$. The gap and minimax-risk lower bounds are rounded down.}
\label{tab:horizon-witness}
\begin{tabular}{rrrrr}
\toprule
$m$ & $B$ & $mB$ & Target gap & Risk at least\\
\midrule
128 & 16 & 2048 & .67185039 & .31929690\\
128 & 64 & 8192 & .28196053 & .13400174\\
10000 & 64 & 640000 & .14217291 & .06756767\\
128 & 256 & 32768 & .01663769 & .00790706\\
\bottomrule
\end{tabular}
\end{table}

Depth determines what is visible; the unit count determines whether a visible distinction can be resolved. Matching $B$ moments gives exactly the same count law, regardless of the number of units, yielding the $B^2$ obstruction. Matching fewer moments near zero gives count laws that differ, but too little for $m$ units to distinguish. Matching order $\log m$ moments yields the $B\log m$ constraint. The two-point bound \citep{tsybakov2009} converts these gaps into estimation error. Related moment-matching arguments appear in nonsmooth functional estimation \citep{cailow2011,jiao2015,wuyang2016}, support-size estimation \citep{wuyang2019}, symmetric functionals \citep{han2018}, and mixtures \citep{wuyang2020mixtures}.

For attainability, let $P_{N,d}$ be the degree-$d$ truncation of the Chebyshev expansion of $g_N$, where $d\le B/2$. In the degree-$B$ Bernstein basis, write $P_{N,d}(p)=\sum_c a_c\binom Bc p^c(1-p)^{B-c}$. Then $a_{C_i}$ is unbiased for $P_{N,d}(p_i)$ conditional on $p_i$. Clipping its sample mean to $[0,1]$ gives an estimator $\widehat R_d$ satisfying, in both experiments,
\begin{equation}
\sup\E|\widehat R_d-R|
\le2e^{-d^2/N}+4m^{-1/2}e^{2d^2/B}.
\label{eq:horizon-estimator}
\end{equation}
Higher degree reduces approximation error but can produce large, fluctuating count scores. Averaging those scores then requires more units. The coefficient bound $\max_c|a_c|\le4e^{2d^2/B}$ quantifies this cost; both coefficient size and approximation accuracy determine the estimation error. Taking $d=\lfloor\min\{B/2,\sqrt{B\log m/16}\}\rfloor$ balances the two terms and makes both vanish under \eqref{eq:horizon}. The required information is in the pooled counts, even when individual unit probabilities cannot be accurately estimated at depth $B$. Appendix~\ref{app:horizon} proves the coefficient bound, lower bounds, and fixed-bank transfer.

Even exponentially many units need not suffice. Take $B=\lfloor N^{2/3}\rfloor$ and let $\log m$ grow as $N^{1/4}$. The compatible range shrinks to zero because depth exceeds the square-root threshold. Yet $B\log m$ grows only as $N^{11/12}$, and finite-sample minimax error tends to $1/2$. The idealized experiment determines the target, while the finite sample leaves worst-case error approaching that of a constant guess. In this regime consistency requires $\log m$ to grow faster than $N/B$. The matching exponential orders in \eqref{eq:horizon-risk} describe this statistical cost across growing depths, unit counts, and horizons.

A preselected polynomial count score also gives a finite-sample population interval by combining uniform approximation error with concentration of its empirical mean. Appendix~\ref{app:additional} gives the construction and Appendix~\ref{app:numerical} reports its numerical widths.

\section{Sequential inference}\label{sec:adaptive}

The capped experiment above fixes how deeply each unit can be observed. A sequential benchmark instead permits further measurements on its named units. The depth constraint makes these revisits valuable, and their allocation depends on the precision objective. We first construct taskwise intervals valid throughout adaptive sampling and stopping, then compare them with direct observation of the average failure score.

Let fixed unit $i\in\{1,\ldots,T\}$ have unknown success probability $p_i$. At global time $t$, a sampling design chooses a unit using the observed history and receives a fresh conditionally Bernoulli$(p_i)$ measurement. Write $n_i(t)$ and $s_i(t)$ for the draws and successes assigned to unit $i$. This predictable allocation includes fixed schedules, data-dependent switching, and stopping rules. The unit probabilities are fixed for this experiment. For $a,b>0$, define the beta-mixture likelihood ratio for a hypothesized $p\in(0,1)$,
\begin{equation}
M_i(p;t)=\frac{\mathrm B(a+s_i,b+n_i-s_i)}{\mathrm B(a,b)
 p^{s_i}(1-p)^{n_i-s_i}}.
\label{eq:mixture}
\end{equation}
Here $\mathrm B$ is the beta function, and the counts are evaluated at $t$. At $n_i=0$, set $M_i=1$; the endpoint values use continuous limits. For $\alpha_i=\alpha/T$, take the closure of $\{p:M_i(p;t)<1/\alpha_i\}$ to obtain $[\ell_i(t),u_i(t)]$, including endpoints when appropriate. In computation we use $a=b=1/2$. Beta-mixture test martingales provide the time-uniform probability statement \citep{howard2021}; our construction applies it to the fixed-design functional and its allocation objective. 

Define the failure-probability endpoints
\begin{align}
L_t&=T^{-1}\sum_i(1-u_i(t))^N,\nonumber\\
U_t&=T^{-1}\sum_i(1-\ell_i(t))^N.\label{eq:endpoints}
\end{align}
\begin{theorem}[Time-uniform confidence interval]\label{thm:anytime}
Under the stated conditional Bernoulli model, for every predictable unit-allocation policy and every $\alpha\in(0,1)$,
\begin{equation}
\Pr\{\forall t\geq0:\ R_N^{\rm fix}\in[L_t,U_t]\}
\geq1-\alpha.
\label{eq:anytime}
\end{equation}
The reflected interval is simultaneously valid for fixed-design pass@$N$, including at data-dependent stopping times.
\end{theorem}

The taskwise intervals form a rectangle of possible probability vectors. Ville's inequality controls the nonnegative processes $M_i(p_i;t)$ under predictable selection; summing the unitwise error probabilities gives coverage for the average failure probability. This permits sampling and stopping to respond to the interval width. A predictive distribution guides measurement choices, and inference uses the observed outcomes. Appendix~\ref{app:anytime} gives the proof and inversion conditions.

To choose which unit to sample next, we use the width of \eqref{eq:anytime}. It decomposes as $T^{-1}\sum_i w_i$, where
\begin{equation}
w_i(s,n)=(1-\ell_i(s,n))^N-(1-u_i(s,n))^N.
\label{eq:width}
\end{equation}
After an initial 16 draws per unit, we allocate blocks of $h=16$. To score a candidate unit, put a Jeffreys predictive distribution $K\sim\operatorname{BetaBinomial}(h,s+1/2,n-s+1/2)$ on the block's number of successes and calculate
\begin{equation}
G_i=w_i(s,n)-\E\{w_i(s+K,n+h)\mid s,n\}.
\label{eq:gain}
\end{equation}
The next block goes to a unit with maximal $G_i$, with deterministic tie breaking. We call this width-directed allocation. It maximizes the predicted width reduction from one additional block; \eqref{eq:anytime} is recomputed from the observed counts. Comparators are uniform block allocation, blockwise hardest-first (fewest successes, breaking ties by shallower depth), and a Jeffreys posterior-variance rule for $(1-p_i)^N$. All policies share the initial observations and, within a replicate, reveal prefixes of the same pre-generated stream for each unit.

For fixed interior probabilities and a large total budget, interval width and estimator variance give distinct allocation objectives. Their weights depend on the sensitivity of the nonlinear failure score to each unit's probability. Width and variance also favor different designs for observable stratified means \citep{hait2026}; the next two propositions give the designs for this latent-probability functional.

\begin{proposition}[Asymptotic interval width]\label{prop:oracle}
Fix integers $N,T\geq1$, $a,b>0$, $\alpha\in(0,1)$, and $p_i\in(0,1)$. Suppose a predictable allocation has $n_i(M)/M\to\pi_i>0$ almost surely as its total number of draws $M\to\infty$, for a deterministic simplex vector $\pi$. Put
\begin{equation}
c_i=N(1-p_i)^{N-1}\sqrt{p_i(1-p_i)}.
\label{eq:oracleweight}
\end{equation}
Then the width $W_M=U_M-L_M$ of \eqref{eq:endpoints} satisfies, almost surely,
\begin{equation}
\frac{W_M}{\sqrt{\log M/M}}
\longrightarrow\frac2T\sum_{i=1}^T\frac{c_i}{\sqrt{\pi_i}}.
\label{eq:oraclewidth}
\end{equation}
The leading constant is minimized by $\pi_i^{\rm rect}=c_i^{2/3}/\sum_jc_j^{2/3}$.
\end{proposition}

These shares minimize the leading width for fixed interior probabilities and positive limiting shares. We use them as a design reference and examine the greedy rule separately at finite budgets. At $p_i=0$ or $1$, the exact confidence widths remain defined; the interior expansion in \eqref{eq:oraclewidth} is replaced by endpoint behavior. The next proposition gives the allocation for estimator variance.

\begin{proposition}[Asymptotic estimator variance]\label{prop:scalar}
Under the interior-parameter and positive-share conditions of Proposition~\ref{prop:oracle}, let $\widehat p_i=s_i(M)/n_i(M)$ and $\widehat R_M=T^{-1}\sum_i(1-\widehat p_i)^N$. Then
\begin{equation}
\sqrt M(\widehat R_M-R_N^{\rm fix})
\ \Rightarrow\
\mathcal N\!\left(0,\frac1{T^2}\sum_i\frac{c_i^2}{\pi_i}\right).
\label{eq:scalarvariance}
\end{equation}
This variance is minimized by $\pi_i^{\rm var}=c_i/\sum_jc_j$.
\end{proposition}

The difference is visible without taking another limit. If one unit's $c_i$ is eight times another's, the width-minimizing shares have ratio four, whereas the variance-minimizing shares have ratio eight. The rectangle objective spreads measurements more evenly because it adds separate unitwise uncertainty widths; scalar variance permits a more concentrated allocation. Both emphasize probabilities near the transition between likely failure and likely success: $c(p)^2=N^2p(1-p)^{2N-1}$ peaks at $p=1/(2N)$. The units with the fewest observed successes can consequently differ from those that contribute most to uncertainty about the target. Appendix~\ref{app:allocation} proves both limits.

A direct scalar score measures the same fixed-benchmark target. At each episode start, choose a unit uniformly with replacement and collect fresh outcomes until success or $N$ failures. The all-failure indicator $Z$ has conditional mean $R_N^{\rm fix}$ given the episode-start history. Applying the beta-mixture interval to these scores gives simultaneous coverage at every completed-episode index, including the random index reached at a generation-budget checkpoint. Unfinished episodes use budget and supply no score. Taskwise inference retains shallow prefixes and allows targeted revisits; direct scoring concentrates inference on the average and terminates early after success. We compare their precision on common task distributions. Direct scoring's expected episode cost on unit $i$ is $\sum_{k=0}^{N-1}(1-p_i)^k$, because the $k$th additional attempt is made only after $k$ failures. This cost is small for units with frequent success and approaches the horizon for rare-success units.

\section{Experiments}\label{sec:experiments}

\subsection{Population estimation}

Known probabilities separate approximation bias from sampling variation. We compute both for the unclipped estimator and use shared samples to measure error after clipping to the target range. We examine the estimator in \eqref{eq:horizon-estimator} with known population parameters. The design varies $N\in\{64,256\}$, $B/\sqrt N\in\{1/2,1,2,4\}$, and $m\in\{128,1024,8192,65536\}$. Four populations cover a homogeneous rare probability $p=.1/N$, a homogeneous transition probability $p=1/N$, equal masses at $\{0,1/N,8/N,1\}$, and equal masses at $\{.1,.3,.6,.9\}$. For each population we also use a fixed bank with the same deterministic proportions. Each of the 256 design--population--experiment cells has 1,000 independent replicates. Bernstein coefficients are computed as rational numbers from the Chebyshev expansion before sampling. The degree is fixed before sampling by the rule after \eqref{eq:horizon-estimator}.

Appendix~\ref{app:simulations} separates depth and unit count across all four populations. At $N=256$ and $B=64$, the mixed-population error is $.1331$ at $m=128$ and $.0905$ at $m=8192$. Increasing $m$ to 65,536 changes little because the prescribed degree remains six, with approximation bias $.09058$. The interior population has much smaller error at greater depth, whereas the rare population retains substantial truncation bias. The fixed-bank counterparts, reported together in Appendix~\ref{app:simulations}, have no larger sampling variance. Both experiments have the same target and approximation bias at the specified probability weights. Sampling new units adds variation in their latent probabilities; the fixed bank keeps this composition constant. Their variance difference isolates the cost of learning the population composition. With a homogeneous probability, the two sampling variances are equal.

Error need not decrease monotonically with $m$: at $N=64,B=32$, increasing $m$ from 1,024 to 8,192 changes the prescribed degree from three to four and increases transition-population error from $.0451$ to $.1042$. Higher degree improves the uniform approximation bound, but need not reduce bias at a particular probability. These experiments measure error on the specified populations; Table~\ref{tab:horizon-witness} gives population pairs that lower-bound worst-case error.

\begin{figure*}[t]
\centering
\includegraphics[width=\textwidth]{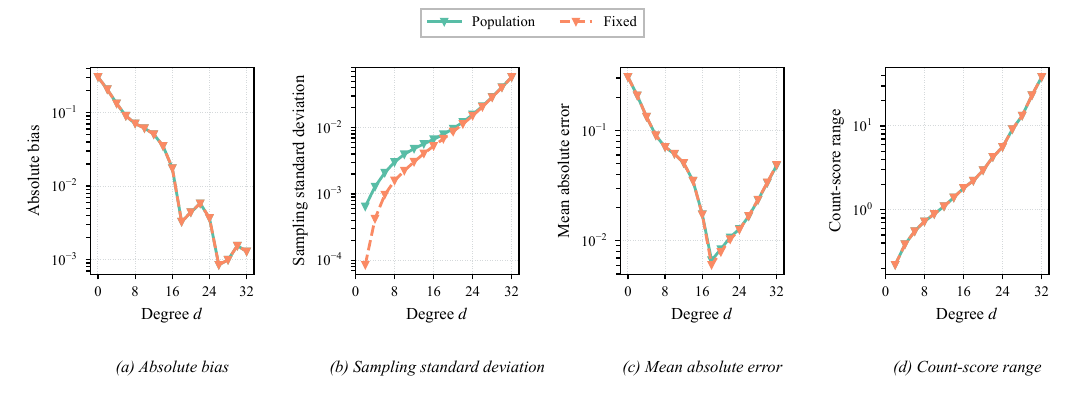}
\caption{The estimator's degree tradeoff at $(N,B,m)=(256,64,8192)$ for the mixed population and the corresponding fixed bank. Panels show absolute bias, sampling standard deviation, mean absolute error, and the range of count-score coefficients. Bias, variance, and coefficient range are computed from the count laws; error uses 1,000 shared replicates per experiment. Zero standard deviation and coefficient range at degree zero are omitted on logarithmic axes.}
\label{fig:degree-main}
\end{figure*}

For the mixed population, we also evaluate all even degrees from zero to $B/2$ on shared samples at $(N,B,m)=(256,64,8192)$. Increasing the degree from 18 to 32 reduces absolute bias from $.00327$ to $.00129$ but increases the standard deviation from $.00794$ to $.05831$; mean absolute error rises from $.00665$ to $.04820$. The paired sweep isolates the effect of degree on approximation and sampling variation. Figure~\ref{fig:degree-main} connects this tradeoff to the growth of the count-score coefficients. Appendix~\ref{app:simulations} gives all 256 cells, interval checks, and Monte Carlo uncertainty.

\subsection{Sequential inference}

We check Theorem~\ref{thm:anytime} using eight known probability vectors with $T=8$ and $N=64$: the all-zero and all-one boundaries, a single rare unit among easy units, a homogeneous vector at $p=1/64$, and four heterogeneous vectors spanning rare and interior probabilities. Each vector has 250 independent replicates, with paired streams across the four policies. After four initial draws per unit, policies allocate 16-draw blocks. We check inclusion jointly at budgets 128, 256, 512, 1,024, and 2,048, and at the first checkpoint with width at most $.2$ (or the final checkpoint). There are no exclusions in any profile--policy cell. The simultaneous one-sided 95\% Monte Carlo upper bound on each exclusion rate is $.02552$. Appendix~\ref{app:simulations} gives the vectors and stopping records.

Propositions~\ref{prop:oracle} and \ref{prop:scalar} are checked separately at $N=8$, $T=4$, and $p=(.01,.04,.1,.3)$. Deterministic allocations approximate uniform shares, $\pi^{\rm rect}$, and $\pi^{\rm var}$, at budgets $10^3$ through $10^6$, with 1,000 independent count samples per cell. Scaled variances are within 13\% of their predicted limits across these cells. Width convergence is slower: under $\pi^{\rm rect}$, the median ratio to the leading term decreases from $1.415$ to $1.253$. Appendix~\ref{app:simulations} gives the limiting constants. At these budgets, the limiting shares describe a design objective more accurately than the leading term predicts numerical width. Shared probabilities and counts isolate the choice of precision criterion.

We also run the actual width-directed rule at these same probabilities, using 40 independent streams, 16 initial draws per unit, and 16-draw blocks. Budgets range from 1,024 to 65,536. The median total absolute difference between its allocation shares and $\pi^{\rm rect}$ decreases from $.0831$ to $.00964$. Figure~\ref{fig:greedy} reports every unit's shares and Monte Carlo uncertainty. This checks finite-budget behavior of the greedy rule separately from the deterministic designs used to evaluate the two asymptotic formulas.

\subsection{Application to model evaluation}

Inference-time scaling studies the performance gained from additional computation \citep{snell2025,setlur2025,blum2026}, and output assessment evaluates individual responses \citep{dhillon2026}. We keep the generator and scoring rule fixed and study success within $N$ independent attempts on mathematical and programming tasks \citep{hendrycks2021,li2022}. The public profiles use Llama-3-Instruct with 8 or 70 billion parameters, denoted 8B and 70B. Tables abbreviate CodeContests as Code. Each retained Monkey Business task's first 10,000 Boolean outcomes define a frequency $\widetilde p_i$. Independent Bernoulli streams at these probabilities, paired across policies, have reference $T^{-1}\sum_i(1-\widetilde p_i)^{1000}$. Coverage is evaluated at this empirical probability vector. We use $N=1000$, $\alpha=.05$, budgets 4,096--32,768, 100 replicates for GSM8K/70B and MATH/70B, and 50 for GSM8K/8B and CodeContests/70B.

The separate direct-score comparison uses seven task--model profiles and 40 paired replicates per configuration. It shares the empirical task probabilities and generation budgets with the taskwise comparison; every attempt is charged, including unfinished episodes. Taskwise policies begin with 16 outcomes per task, while direct scoring begins with its first episode. Initialization costs 2,032--2,240 attempts across these profiles, all included in the reported budget. Each taskwise policy pays this cost before directing revisits. Direct scoring uses completed episodes from the start; its usable sample count depends on their lengths. Table~\ref{tab:direct-main} compares the width-directed taskwise interval with direct scalar scoring at 8,192 attempts. Direct scoring is narrower on both MATH and CodeContests configurations. Taskwise inference is narrower on both GSM8K configurations and on MiniF2F. Appendix~\ref{app:model-evaluation} reports all policies and budgets, together with the separate 50- and 100-replicate allocation study.

\begin{table}[t]
\caption{Median 95\% interval widths at 8,192 attempts, from 40 paired replicates. The taskwise column uses width-directed allocation. Direct scoring charges unfinished episodes.}
\label{tab:direct-main}
\centering\small
\setlength{\tabcolsep}{4pt}
\begin{tabular}{lrr}
\toprule
Profile & Taskwise & Direct\\
\midrule
GSM8K/70B & .007235 & .009174\\
GSM8K/8B & .000675 & .002868\\
MATH/70B & .118389 & .088243\\
Code/70B & .820076 & .614970\\
MATH/8B & .267133 & .172228\\
Code/8B & .935951 & .556674\\
MiniF2F/70B & .594456 & .609926\\
\bottomrule
\end{tabular}
\end{table}

We also generated Qwen2.5-3B-Instruct completions \citep{qwen2024} for two disjoint sets of 128 GSM8K test problems \citep{cobbe2021}, using two generation seeds on the first set and one on the second. Each run uses 8,192 completions per policy, 16 initial draws per task, 16-draw blocks, and the pass@1000 interval. Policies share each task's completion prefixes within a run.

\begin{table}[!ht]
\caption{Numerically computed 95\% interval widths from fresh Qwen2.5-3B-Instruct generations on GSM8K at 8,192 completions per policy. A and B are disjoint 128-task subsets; rows A1 and A2 use distinct generation seeds. Smaller is better.}
\label{tab:live}
\centering\small
\setlength{\tabcolsep}{3pt}
\begin{tabular}{lrrrr}
\toprule
Run & Uniform & Hardest & Variance & Width \\
\midrule
A1 & .07813 & .09427 & .09427 & \textbf{.05479} \\
A2 & .07813 & .09427 & .09427 & \textbf{.04688} \\
B & .04561 & .001189 & \textbf{.000979} & .007853 \\
\bottomrule
\end{tabular}
\end{table}

Table~\ref{tab:live} shows narrower width-directed intervals than uniform in all three paths, by 29.9\%, 40.0\%, and 82.8\%. The competing adaptive rules are worse than uniform on A but substantially better than width-directed allocation on B: the preferred allocation changes with the task set. A1 and A2 yield different width-directed widths on the same tasks as their observed outcomes change. Across runs, 99.28--99.85\% of completions have a parsable final answer; missing markers count as incorrect. These paths compare precision through interval width; their true task success probabilities remain unobserved. 

\section{Conclusion}\label{sec:conclusion}

Long-horizon pass@$N$ estimation is governed jointly by observation depth and the number of units. The minimax consistency condition separates information retained by the count law from statistical recovery of that information. A direct polynomial count score attains the condition and matches population risk bounds in exponential order. The characterization applies to unrestricted success-probability distributions; a specified parametric family changes the comparison class. For a revisitable benchmark, valid sequential intervals support additional measurements on fixed units. Taskwise inference and direct scalar scoring offer different precision--cost tradeoffs, and their ordering changes across task distributions. The joint resource condition quantifies how depth extends the horizon for estimating rare success.

\clearpage
\bibliographystyle{abbrvnat}
\bibliography{references}

\clearpage
\onecolumn
\raggedbottom
\appendix
\numberwithin{theorem}{section}

\section{Population estimation}

\subsection{Identifiability}\label{app:identifiability}

\begin{proof}[Proof of Theorem~\ref{thm:duality}]
The kernels $b_{c,B}$ span $\Pcal_B$. Hence $q(F_+)=q(F_-)$ iff their moments through degree $B$ agree, and
\[
|\Theta_\phi(F_+)-\Theta_\phi(F_-)|
=\left|\int(\phi-P)\,d(F_+-F_-)\right|
\le2\|\phi-P\|_\infty,\qquad P\in\Pcal_B.
\]
If $E=E_B(\phi)>0$, Chebyshev alternation \citep{trefethen2019,devore1993} gives $P^*$ and $x_0<\cdots<x_{B+1}$ in $[0,1]$ with $(\phi-P^*)(x_j)=\sigma(-1)^jE$, $\sigma\in\{-1,1\}$. Set
\[
\lambda_j=\prod_{k\ne j}(x_j-x_k)^{-1},\qquad
\nu=\frac{\sigma(-1)^{B+1}}{\sum_j|\lambda_j|}\sum_j\lambda_j\delta_{x_j}.
\]
Lagrange interpolation and $\operatorname{sgn}\lambda_j=(-1)^{B+1-j}$ give
\[
\int P\,d\nu=0\ (P\in\Pcal_B),\quad
\|\nu\|_{\rm TV}=1,\quad \int\phi\,d\nu=E,\quad
\nu^+([0,1])=\nu^-([0,1])=\tfrac12.
\]
Thus $F_\pm=2\nu^\pm$ attain the gap $2E$ on at most $B+2$ points. For $E=0$, the upper bound gives equality.
\end{proof}

The compact moment fiber has a closed target range with semicontinuous endpoints. Its midpoint is measurable and has worst-case error $E_B(g_N)$; the following proof gives the finite-data lower bound.

\begin{proof}[Proof of Theorem~\ref{thm:adaptive-depth}]
For $x\in\{0,1\}^B$ with $c$ successes,
\[
\Pr_F(X=x)=\int p^c(1-p)^{B-c}\,dF(p)=q_c(F)/\binom Bc.
\]
A count followed by a uniform ordering therefore generates each complete string. Revealing independent strings according to the policy and its private randomness is an $F$-independent kernel, also for $B=0$. Equality on finite prefixes extends to countably many entering units.

For the attaining pair, let $Q$ be the common transcript law and $\theta_\pm=\Theta_\phi(F_\pm)$. Then
\begin{align*}
Q\{\operatorname{diam}(C)\ge2E_B(\phi)\}
&\ge Q\{\theta_+,\theta_-\in C\}\ge1-2\alpha,\\
\max_\pm\E_Q|\widehat\theta-\theta_\pm|
&\ge\tfrac12\E_Q\bigl(|\widehat\theta-\theta_+|+|\widehat\theta-\theta_-|\bigr)
\ge E_B(\phi).\qedhere
\end{align*}
\end{proof}

\label{app:depth}

\begin{proof}[Proof of Theorem~\ref{thm:sqrt}]
For $P\in\Pcal_B$ and $E=\|g_N-P\|_\infty$, Markov's inequality on $[0,1]$ gives
\[
d_N(u)-2E\le|P(0)-P(u)|\le2B^2u\|P\|_\infty\le2B^2u(1+E),
\]
which yields \eqref{eq:lower}. Expanding $\cos^{2N}(\theta/2)$ gives
\begin{equation}
g_N(p)=\sum_{j=0}^N\gamma_{j,N}T_j(1-2p),\qquad
\gamma_{0,N}=4^{-N}\binom{2N}{N},\quad
\gamma_{j,N}=2\,4^{-N}\binom{2N}{N-j}\ (j\ge1).
\label{eq:chebyshev}
\end{equation}
Since $\gamma_{j,N}\ge0$, $\sum_j\gamma_{j,N}=1$, and $|T_j|\le1$, truncation and Hoeffding give
\[
E_B(g_N)\le\sum_{j>B}\gamma_{j,N}
=\Pr(|X-N|>B)\le2e^{-B^2/N}.
\]
If $B^2/N\to0$, take $s=\sqrt{N/(1+B^2)}$ and $u=s/N$. Then $s\to\infty$, $B^2u\to0$, and $d_N(u)\ge1-e^{-s}\to1$, proving $W_{B,N}\to1$. If $B^2/N\to\infty$, the upper bound gives $W_{B,N}\to0$; the constant approximant $1/2$ bounds all widths by one.
\end{proof}

\begin{figure}[H]
\centering
\includegraphics[width=\textwidth]{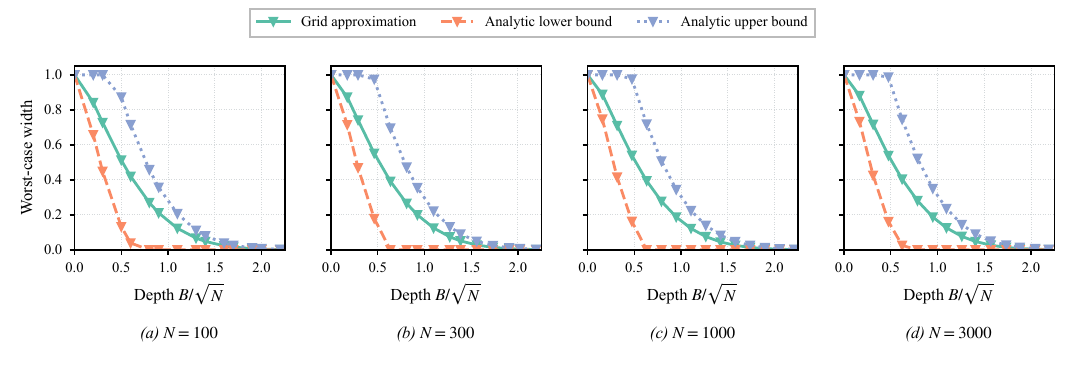}
\caption{The depth transition across four target budgets. Each panel shows the worst-case population width against normalized depth $B/\sqrt{N}$. Points are grid solutions of the uniform approximation problem; dashed and dotted curves are analytic lower and upper bounds. The shared horizontal scale makes the transition visible across $N$.}
\label{fig:width}
\end{figure}

\subsection{Minimax estimation}\label{app:horizon}

Throughout, $1\le B<N$ and $m\ge2$. Counts are independent: either $p_i\overset{\rm iid}\sim F$ or the $p_i$ form a fixed bank. Write $P_{N,d}$ for the truncation of \eqref{eq:chebyshev}; its bias is at most $2e^{-d^2/N}$.

\begin{lemma}[Bernstein coefficients]\label{lem:horizon-coeff}
For integer $0\le d\le B/2$, the degree-$B$ coefficients of $T_d(1-2p)$ satisfy
\[
A_{B,d,c}=\binom Bc^{-1}\sum_{j=0}^d(-1)^j\binom{2d}{2j}\binom{B-d}{c-j},\qquad
\max_c|A_{B,d,c}|\le4e^{2d^2/B}.
\]
Out-of-range binomial coefficients are zero.
\end{lemma}
\begin{proof}
Coefficient comparison in
\[
H(z)=(1+z)^BT_d\!\left(\frac{1-z}{1+z}\right)
=\frac{(1+z)^{B-d}}2\{(1+i\sqrt z)^{2d}+(1-i\sqrt z)^{2d}\}
\]
gives the formula, with $|A_{B,d,0}|=|A_{B,d,B}|=1$. For $0<c<B$, put $r=c/(B-c)$, $v=(c/B)(1-c/B)$, $z=re^{i\theta}$, and $u=2\sqrt v|\sin(\theta/2)|$. Using $d\le B/2$ and $\log(1\pm u)\le\pm u$,
\[
\frac{|H(z)|}{(1+r)^B}
\le(1-u^2)^{(B-d)/2}\frac{(1+u)^d+(1-u)^d}{2}
\le e^{-Bu^2/4+du}\le e^{2d^2/B}e^{-Bu^2/8}.
\]
For $b_c=\Pr\{\operatorname{Binomial}(B,c/B)=c\}$, Cauchy's formula, $\sin(|\theta|/2)\ge|\theta|/\pi$, and Stirling's bounds yield
\begin{align*}
|A_{B,d,c}|&\le\frac{e^{2d^2/B}}{2\pi b_c}\int_{-\pi}^{\pi}e^{-(Bv/2)\sin^2(\theta/2)}\,d\theta
\le\frac{e^{2d^2/B}}{b_c}\sqrt{\frac\pi{2Bv}},\\
b_c&\ge\frac{e^{-1/6}}{\sqrt{2\pi Bv}},\qquad
|A_{B,d,c}|\le\pi e^{1/6}e^{2d^2/B}<4e^{2d^2/B}.
\end{align*}
\end{proof}

For the Bernstein coefficients $a_c$ of $P_{N,d}$, Lemma~\ref{lem:horizon-coeff}, $\sum_{j\le d}\gamma_{j,N}\le1$, and independence give
\[
D(a)\le8e^{2d^2/B},\quad \E[a_{C_i}\mid p_i]=P_{N,d}(p_i),\quad
\operatorname{Var}\!\left(m^{-1}\sum_i a_{C_i}\right)\le D(a)^2/(4m).
\]
Bias plus standard deviation proves \eqref{eq:horizon-estimator}; clipping to $[0,1]$ cannot increase absolute error.

\begin{lemma}[Localized count laws]\label{lem:horizon-local}
For $1\le L<B$ and $a=L/(8eB)$, two populations on $[0,a]$ have target gap $2E_L((1-a\,\cdot)^N)$ and one-unit count-law total variation at most $4^{-(L+1)}$.
\end{lemma}
\begin{proof}
Push the attaining pair for $h(x)=(1-ax)^N$ forward by $x\mapsto ax$. Their moments match through $L$, so
\[
\sum_c(q_{0,c}-q_{1,c})z^c
=\sum_{j>L}\binom Bj(z-1)^j\int p^j\,d(F_0-F_1).
\]
Using $|\int p^j\,d(F_0-F_1)|\le a^j$ and $\|(z-1)^j\|_{\ell_1}=2^j$,
\[
\TV(q_0,q_1)\le\frac12\sum_{j>L}\binom Bj(2a)^j
\le\frac12\sum_{j>L}\frac{(L/(4e))^j}{j!}
\le\frac{4^{-(L+1)}}{2(1-1/(4e))}\le4^{-(L+1)}.
\]
The last sum uses $j!\ge(j/e)^j$ for its first term and successive-term ratio at most $1/(4e)$.
\end{proof}

The absolute-loss two-point bound is $\Delta(1-\TV)/2$ for target gap $\Delta$. Since product total variation is at most $m$ times one-unit variation,
\begin{equation}
\mathcal R^{\rm pop}_{m,B,N}\ge E_B(g_N),\qquad
\mathcal R^{\rm pop}_{m,B,N}\ge(1-m4^{-(L+1)})_+E_L((1-a\,\cdot)^N).
\label{eq:horizon-lower}
\end{equation}
For a fixed bank use $F_j^{\otimes m}$ as two priors. The data laws remain $q_j^{\otimes m}$, while the empirical target differs in expected absolute value from $R_N(F_j)$ by at most $1/(2\sqrt m)$. The triangle inequality transfers both lower bounds after this subtraction.

\begin{lemma}[Endpoint approximation]\label{lem:horizon-endpoint}
For $0<a\le1$, $K=Na$, integer $d\ge1$, and $0<v<1$, set $A_d(v)=T_d((1+v)/(1-v))=\cosh(2d\operatorname{arctanh}\sqrt v)$. Then
\[
E_d((1-a\,\cdot)^N)\ge\left[\frac{1-A_d(v)e^{-Kv}}{1+A_d(v)}\right]_+.
\]
\end{lemma}
\begin{proof}
For $h(x)=(1-ax)^N$ and $\|h-P\|_\infty\le\epsilon$, exterior Chebyshev extremality on $[v,1]$ gives
\[
1-\epsilon\le P(0)\le|P(0)|
\le A_d(v)\|P\|_{[v,1]}\le A_d(v)(\epsilon+e^{-Kv}).
\]
Rearranging proves the bound. For fixed $\kappa>0$, choose $s$ with $\cosh(2\sqrt s)e^{-\kappa s}<1$. Then
\begin{align*}
d\to\infty,\ K/d^2\ge\kappa,\ v=s/d^2
&\ \Longrightarrow\ \liminf E_d(h)\ge
\frac{1-\cosh(2\sqrt s)e^{-\kappa s}}{1+\cosh(2\sqrt s)}>0,\\
K/d^2\to\infty,\ v=(Kd^2)^{-1/2}
&\ \Longrightarrow\ A_d(v)\to1,\ e^{-Kv}\to0,\ E_d(h)\to\tfrac12.
\end{align*}
The second implication also holds for bounded $d$; $1/2$ is a constant upper approximant.
\end{proof}

\begin{proof}[Proof of Theorem~\ref{thm:horizon}]
Put $H=\min\{B^2,B\log m\}$, $L=\lceil\log_2m\rceil$, and $d=\lfloor\min\{B/2,\sqrt{B\log m/16}\}\rfloor$. Equation~\eqref{eq:horizon-estimator} gives, for $s\in\{\mathrm{pop},\mathrm{fix}\}$,
\[
N/H\to0\ \Longrightarrow\ d^2/N\to\infty,\qquad
\mathcal R^s_{m,B,N}\le2e^{-d^2/N}+4m^{-3/8}\to0.
\]
If $N/H\not\to0$, take a subsequence satisfying one of
\begin{align*}
N/B^2\ge\kappa>0
&\ \Longrightarrow\ \liminf E_B(g_N)>0,\\
N/B^2\to0,\ N/(B\log m)\ge\kappa>0
&\ \Longrightarrow\ L<B,\ m4^{-(L+1)}\le1/(4m),\ \liminf N/(8eBL)>0.
\end{align*}
The first uses Lemma~\ref{lem:horizon-endpoint} with $a=1,d=B$; bounded $B$ gives limit $1/2$. In the second, $B\le L$ contradicts the two ratios. Use the same lemma with $a=L/(8eB),d=L$ and \eqref{eq:horizon-lower}. Both risks stay positive, since the fixed-bank correction $1/(2\sqrt m)$ vanishes.

For $N/H\to\infty$, Lemma~\ref{lem:horizon-endpoint} gives
\begin{align*}
B\le L:&\quad B^2/H\le2/\log2,\quad E_B(g_N)\to\tfrac12,\\
B>L:&\quad H=B\log m,\quad N/(8eBL)\to\infty,\quad
(1-m4^{-(L+1)})E_L((1-a\,\cdot)^N)\to\tfrac12.
\end{align*}
The constant estimator $1/2$ proves the matching upper bound. The transcript kernel of Appendix~\ref{app:identifiability} and the admissibility of all $mB$ draws identify capped-policy and count risks.

For \eqref{eq:horizon-risk}, write $z=H/N$. If the unfloored degree is at least one, then $d^2\ge H/64$ and $z\le\log m$, giving
\[
\mathcal R^{\rm pop}_{m,B,N}\le2e^{-z/64}+4m^{-3/8}\le6e^{-z/64}.
\]
Otherwise $H<16$ and $\mathcal R^{\rm pop}\le1/2$ suffices.

For the lower bound, suppose $K\ge\max\{256,16d\}$. Set $v=16(d+\sqrt K)^2/K^2$ and $u=d^2/K$. Since $\sqrt v\le1/2$,
\begin{align*}
\log A_d(v)&\le\tfrac{32}{3}(u+\sqrt u)\le16u+16/3,\\
Kv&=16(u+2\sqrt u+1),\qquad A_d(v)e^{-Kv}\le e^{-16},\\
E_d((1-a\,\cdot)^N)&\ge c_*e^{-16d^2/K},\qquad
c_*=(1-e^{-16})e^{-16/3}/2.
\end{align*}
The last line uses Lemma~\ref{lem:horizon-endpoint}. For $a=1,d=B$, this gives $E_B(g_N)\ge c_g e^{-C_gB^2/N}$ when $N\ge\max\{256,16B\}$. Otherwise, the first omitted Chebyshev coefficient gives
\[
2\|g_N-P\|_\infty\ge\gamma_{B+1,N},\qquad
E_B(g_N)\ge4^{-N}\binom{2N}{N-B-1}\ge4^{-N}.
\]
Here $N<16B$ implies $N\le256B^2/N$, while $N<256$ gives $4^{-N}\ge4^{-256}$; thus universal $c_g,C_g>0$ suffice.

For a breadth bound, use $F_\pm$ supported on $\{0,1\}$ with masses $1/2\pm1/(8\sqrt m)$ at zero. Their target gap is $1/(4\sqrt m)$, and
\begin{align*}
\chi^2(q_+\|q_-)&=1/(4m-1/4),\\
\TV(q_+^{\otimes m},q_-^{\otimes m})
&\le\tfrac12\sqrt{(1+\chi^2(q_+\|q_-))^m-1}
\le\tfrac12\sqrt{e^{8/31}-1}<\tfrac12,\\
\mathcal R^{\rm pop}_{m,B,N}&\ge1/(16\sqrt m).
\end{align*}
For $B\le L$, the structural bound gives $ce^{-Cz}$. For $B>L$, put $\rho=N/B$. If $\rho\le8192$, then $m^{-1/2}\ge e^{-4096z}$. If $\rho>8192$, the endpoint conditions hold for $d=L$, $K=\rho L/(8e)$, and
\[
\mathcal R^{\rm pop}_{m,B,N}\ge\tfrac78c_*e^{-128eBL/N}
\ge\tfrac78c_*e^{-(256e/\log2)z}
\]
by \eqref{eq:horizon-lower}. These cases prove \eqref{eq:horizon-risk}.
\end{proof}

For the populations in Table~\ref{tab:horizon-witness}, the support coordinates are multiples of $10^{-9}$ and the weights are multiples of $10^{-12}$. Their count laws satisfy $m\TV(q_0,q_1)\le.05$. If $C$ has uniform $95\%$ coverage and $\Delta=|R_N(F_0)-R_N(F_1)|$, then, for $j=0,1$,
\[
\Pr_{F_j}\{\operatorname{diam}(C)\ge\Delta\}
\ge\Pr_{F_j}\{R_N(F_0),R_N(F_1)\in C\}
\ge1-2(.05)-m\TV(q_0,q_1)\ge.85.
\]

\subsection{Population intervals}\label{app:additional}

The same count scores can report uncertainty as well as a point estimate. Before observing the counts, choose coefficients $a_0,\ldots,a_B$ and the degree-$B$ polynomial
\begin{equation}
P_a(p)=\sum_{c=0}^B a_c\binom{B}{c}p^c(1-p)^{B-c}.
\label{eq:surrogate}
\end{equation}
The sample mean of $a_{C_i}$ estimates the population mean of $P_a$.

\begin{theorem}[Population confidence interval]\label{thm:population-certificate}
Let $C_1,\ldots,C_m$ be independent unit counts from \eqref{eq:count}, with $m\geq1$, $0\leq B\leq N$, and $\alpha\in(0,1)$. Fix $a\in\mathbb R^{B+1}$ before observing them. Put $\widehat R_a=m^{-1}\sum_i a_{C_i}$, $D(a)=\max_c a_c-\min_c a_c$, and $\eta_m=\sqrt{\log(2/\alpha)/(2m)}$. For any $\beta(a)\geq\|g_N-P_a\|_\infty$, write $r_a=\beta(a)+D(a)\eta_m$. Then
\begin{equation}
\Pr_F\!\left\{R_N(F)\in[\widehat R_a\pm r_a]\cap[0,1]\right\}
\geq1-\alpha.
\label{eq:population-certificate}
\end{equation}
One computable choice is $\beta(a)=\max_{0\leq k\leq N}|\mathbf1\{k=0\}-v_k|$, where
\begin{equation}
v_k=\sum_c a_c\frac{\binom Bc\binom{N-B}{k-c}}{\binom Nk},
\label{eq:elevation}
\end{equation}
and out-of-range binomial coefficients are zero.
\end{theorem}

The first term bounds approximation bias; the second accounts for sampling variation through Hoeffding's inequality \citep{hoeffding1963}. A linear program chooses coefficients for the planned $(B,N,m,\alpha)$ before observing counts, and \eqref{eq:elevation} checks the residual. The proof below gives the bound. The following stability result relates approximation error to variation in count scores through nearby count laws. Appendix~\ref{app:numerical} describes the rational computation.

\begin{proof}[Proof of Theorem~\ref{thm:population-certificate}]
For the prescribed coefficients, independence and Hoeffding give
\[
\E[a_C]=\int P_a\,dF,\quad
|R_N-\E[a_C]|\le\beta(a),\quad
\Pr\{|\widehat R_a-\E[a_C]|>D(a)\eta_m\}\le\alpha,
\]
with deterministic inclusion if $D(a)=0$. The triangle inequality proves \eqref{eq:population-certificate}. Degree elevation and $b_{k,N}\ge0$, $\sum_kb_{k,N}=1$ give
\[
g_N-P_a=\sum_{k=0}^N(\mathbf1\{k=0\}-v_k)b_{k,N},\qquad
\|g_N-P_a\|_\infty\le\max_k|\mathbf1\{k=0\}-v_k|.
\]
\end{proof}

\begin{theorem}[Approximation stability]\label{thm:stable}
For every integer $B\ge0$, continuous $\phi$, and $\delta\in[0,1]$, let
\[
\omega_{B,\phi}(\delta)=
\sup_{\operatorname{TV}(q(F),q(G))\leq\delta}
|\Theta_\phi(F)-\Theta_\phi(G)|,
\]
where $\operatorname{TV}(q,r)=\frac12\sum_c|q_c-r_c|$. Then
\begin{equation}
\omega_{B,\phi}(\delta)=
\inf_{a\in\mathbb R^{B+1}}
\{2\|\phi-P_a\|_\infty+
\delta(\max_c a_c-\min_c a_c)\}.
\label{eq:stable}
\end{equation}
\end{theorem}

\begin{proof}
Let $\mathcal A=\{F-G:F,G\text{ probability laws on }[0,1]\}$, $\mathcal K_B\mu=(\int b_{c,B}\,d\mu)_c$, and $\operatorname{osc}(f)=\max f-\min f$. The symmetric convex weak-star compact set $\mathcal A$ has support function $\operatorname{osc}(f)$. Norm duality gives
\[
\inf_a\{-a^\top v+2\delta\|a\|_\infty\}
=\begin{cases}0,&\|v\|_1\le2\delta,\\-\infty,&\text{otherwise}.\end{cases}
\]
The integrand is continuous affine in $\mu$ and convex in $a$. Sion's theorem \citep{sion1958} therefore yields
\begin{align*}
\omega_{B,\phi}(\delta)
&=\sup_{\mu\in\mathcal A}\inf_a\left\{\int(\phi-P_a)\,d\mu+2\delta\|a\|_\infty\right\}\\
&=\inf_a\{\operatorname{osc}(\phi-P_a)+2\delta\|a\|_\infty\}\\
&=\inf_a\{\operatorname{osc}(\phi-P_a)+\delta\operatorname{osc}(a)\}\\
&=\inf_a\{2\|\phi-P_a\|_\infty+\delta\operatorname{osc}(a)\}.
\end{align*}
The last two equalities use $P_{a+t\mathbf1}=P_a+t$ and $\min_t\|f-t\|_\infty=\operatorname{osc}(f)/2$.
\end{proof}

\section{Fixed-design inference}

This approach builds on classical confidence sequences \citep{darling1967,robbins1970,lai1976} and test-martingale inference \citep{shafer2011,wasserman2020,ramdas2023}. Bounded-observation confidence sequences also admit concentration-based and betting constructions \citep{kuchibhotla2021,waudby2024}; learned betting functions have also been studied for nonparametric sequential testing \citep{pandeva2024}.

\label{app:anytime}

\begin{proof}[Proof of Theorem~\ref{thm:anytime}]
For $p_i\in(0,1)$ and the Beta$(a,b)$ density $\pi_{a,b}$,
\[
M_i(p_i;t)=\int_0^1(\theta/p_i)^{s_i(t)}
\{(1-\theta)/(1-p_i)\}^{n_i(t)-s_i(t)}\pi_{a,b}(\theta)\,d\theta.
\]
A queried integrand has conditional multiplier mean one; an unqueried one is unchanged. Predictability and Tonelli give $\E[M_i(p_i;t+1)\mid\mathcal F_t]=M_i(p_i;t)$. At the boundaries,
\[
M_i(0;t)=\frac{\mathrm B(a,b+n_i)}{\mathrm B(a,b)},\qquad
M_i(1;t)=\frac{\mathrm B(a+n_i,b)}{\mathrm B(a,b)},
\]
which are nonincreasing. Ville's inequality, the union bound, and decreasing $g_N$ give
\begin{align*}
\Pr\{\exists i,t:M_i(p_i;t)\ge T/\alpha\}&\le\sum_i\alpha/T=\alpha,\\
\{\forall i,t:\ell_i(t)\le p_i\le u_i(t)\}
&\subseteq\{\forall t:L_t\le R_N^{\rm fix}\le U_t\}.
\end{align*}
Equation~\eqref{eq:anytime} follows, including every stopping time.
\end{proof}

For $n>0$, $\log M_i(p;t)$ is convex and minimized at $s/n$. The mixture likelihood does not exceed the maximized Bernoulli likelihood, so the minimum of $M_i$ is at most one. Its strict $T/\alpha$ sublevel set is thus a nonempty interval, with two interior roots when $0<s<n$ and the corresponding endpoint when $s=0$ or $n$. At $n=0$ the interval is $[0,1]$.

\label{app:allocation}

For fixed interior probabilities and a large \emph{total} budget, the interval width gives an allocation benchmark. Precision objectives guide experimental design \citep{huan2024}, cost-aware simulation \citep{bharti2025}, stratified sampling \citep{etore2010,carpentier2011,carpentier2013}, simulation allocation \citep{chen2000}, and adaptive treatment-effect estimation \citep{cook2024,neopane2025,nwankwo2026}. Width and variance also favor different allocations for observable stratified means \citep{hait2026}. Here the weights reflect a nonlinear score of latent probabilities. Best-arm identification targets the largest unit mean \citep{kaufmann2016,garivier2016}; here precision concerns the average failure probability.

\begin{proof}[Proof of Proposition~\ref{prop:oracle}]
Under the stated positive-share assumptions, the bounded unitwise martingale differences give $\widehat p_i\to p_i$ almost surely by Azuma--Hoeffding and Borel--Cantelli. Stirling's formula, uniformly near interior $p_i$, gives
\[
\log M_i(q;M)=n_iD_{\rm KL}(\widehat p_i\|q)-\tfrac12\log n_i+O(1).
\]
At either inversion root $q$, $n_iD_{\rm KL}(\widehat p_i\|q)=\tfrac12\log n_i+O(1)$. The roots tend to $p_i$, and Taylor expansion gives, almost surely,
\begin{align*}
u_i-\widehat p_i&\sim\widehat p_i-\ell_i\sim\sqrt{p_i(1-p_i)\log n_i/n_i},\\
w_i&\sim2c_i\sqrt{\log n_i/n_i},\qquad
\frac{W_M}{\sqrt{\log M/M}}\longrightarrow\frac2T\sum_i c_i/\sqrt{\pi_i}.
\end{align*}
Finally, $\sum_i c_i\pi_i^{-1/2}$ is strictly convex on the positive simplex. Its Lagrange equation $c_i\pi_i^{-3/2}=\text{constant}$ gives the unique minimizer $\pi_i\propto c_i^{2/3}$.
\end{proof}

\begin{proof}[Proof of Proposition~\ref{prop:scalar}]
Let $D_t=e_{I_t}(X_t-p_{I_t})$ under the stated predictable allocation. These bounded vector martingale differences satisfy
\[
\frac1M\sum_{t\le M}\E[D_tD_t^\top\mid\mathcal F_{t-1}]
=\operatorname{diag}\{(n_i/M)p_i(1-p_i)\}
\longrightarrow\operatorname{diag}\{\pi_ip_i(1-p_i)\}.
\]
Boundedness verifies Lindeberg for the martingale CLT. Since $\widehat p_i-p_i=(\sum_tD_{t,i})/n_i$, Slutsky and the delta method give
\[
\sqrt M(\widehat R_M-R_N^{\rm fix})\Rightarrow
\mathcal N\!\left(0,T^{-2}\sum_i c_i^2/\pi_i\right).
\]
Cauchy--Schwarz gives $(\sum_i c_i)^2\le\sum_i c_i^2/\pi_i$, with equality iff $\pi_i\propto c_i$, proving the variance minimum.
\end{proof}

\raggedbottom
\input{supplement}

\end{document}

%% file: supplement.tex
\section{Simulation studies}\label{app:simulations}

The population study uses $N\in\{64,256\}$, $B/\sqrt N\in\{1/2,1,2,4\}$, and $m\in\{128,1024,8192,65536\}$. The four mixing laws have support and weights
\[
(\{.1/N\},1),\quad(\{1/N\},1),\quad
(\{0,1/N,8/N,1\},(1/4,1/4,1/4,1/4)),\quad
(\{.1,.3,.6,.9\},(1/4,1/4,1/4,1/4)).
\]

For $F=\sum_jw_j\delta_{p_j}$, the population experiment samples iid counts from $q_c=\sum_jw_jb_{c,B}(p_j)$; the fixed experiment uses $mw_j$ units with probability $p_j$. The corresponding count histograms have multinomial distributions. Each of the 256 configurations uses 1,000 independent replicates. The truncation degree is $\lfloor\min\{B/2,\sqrt{B\log m/16}\}\rfloor$, selected before sampling. Bernstein coefficients are computed from the binomial identities in the proof.

Writing $\mu_j=\sum_ca_cb_{c,B}(p_j)$, the unclipped estimator has bias and variance
\begin{align*}
b&=\sum_jw_j\mu_j-\sum_jw_j(1-p_j)^N,\\
v_{\rm pop}&=m^{-1}\left\{\sum_cq_ca_c^2-\left(\sum_jw_j\mu_j\right)^2\right\},\\
v_{\rm fix}&=m^{-1}\sum_jw_j\left\{\sum_ca_c^2b_{c,B}(p_j)-\mu_j^2\right\}.
\end{align*}

Bias and variance refer to the unclipped estimator; mean absolute error is evaluated after clipping to $[0,1]$. Its Monte Carlo standard error is $s_e/\sqrt r$, where $s_e$ is the sample standard deviation of the $r$ absolute errors. The degree comparison uses $d\in\{0,2,\ldots,32\}$ at $(N,B,m)=(256,64,8192)$, with the same count samples for all degrees.

\begin{figure}[H]
\centering
\includegraphics[width=\textwidth]{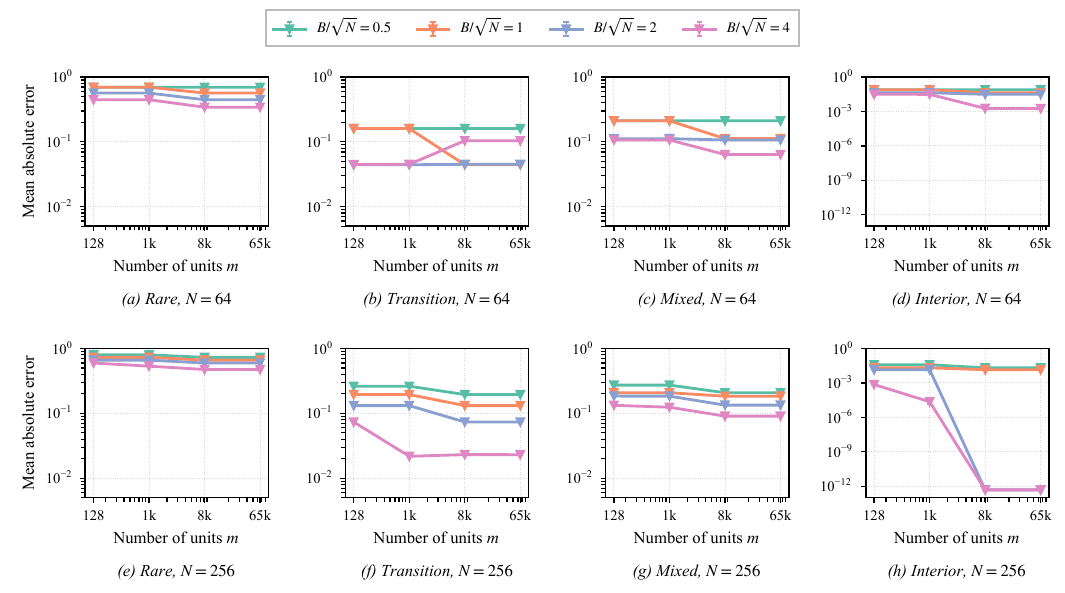}
\caption{Population estimation at a preselected degree. Columns show rare, transition, mixed, and interior populations; rows show $N=64$ and $256$. The horizontal axis varies the unit count $m$; curves distinguish normalized depths $B/\sqrt N$. Each point has 1,000 replicates and bars of $1.96$ Monte Carlo standard errors. Errors use logarithmic scales. Fixed-bank results are in Appendix~\ref{app:simulations}.}
\label{fig:theory}
\end{figure}

\begin{figure}[H]
\centering
\includegraphics[width=\textwidth]{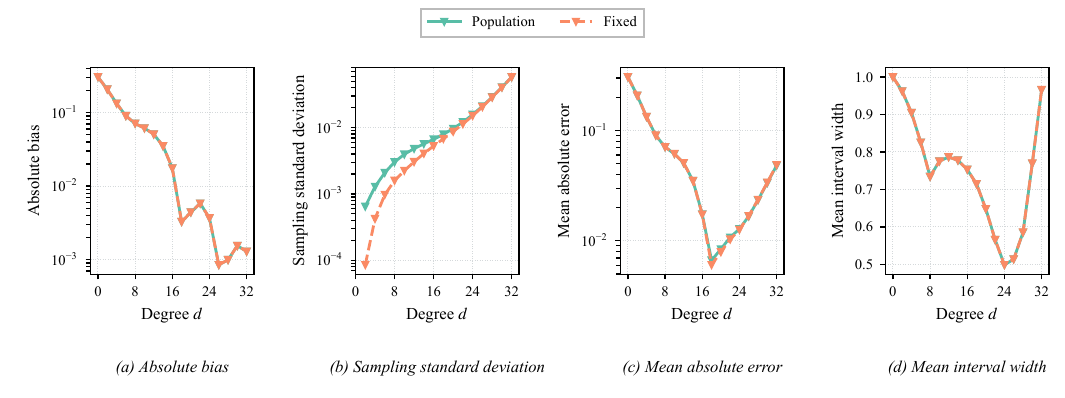}
\caption{Degree dependence for the mixed population and its fixed-bank counterpart at $(N,B,m)=(256,64,8192)$. Bias and standard deviation are computed from the count laws; error and width are averages over 1,000 replicates. The constant estimator at $d=0$ has zero standard deviation, omitted on the logarithmic axis. The two bias curves coincide.}
\label{fig:degree}
\end{figure}

The population intervals use the degree-elevation bias bound and Hoeffding radius. There are no exclusions or empty intervals in the 256 configurations. A Bonferroni-adjusted one-sided 95\% Monte Carlo upper bound on each exclusion probability is $1-(.05/256)^{1/1000}=.00850$. Mean widths range from $.4692$ to $1$; for the mixed population at $N=256,B=64$, they decrease from $.9461$ at $m=128$ to $.8199$ at $m=65536$. Hoeffding applies also to the independent, nonidentically distributed fixed-bank scores.

The allocation check uses $N=8$, $T=4$, $p=(.01,.04,.1,.3)$, $\alpha=.05$, and $M\in\{10^3,10^4,10^5,10^6\}$. Draws are assigned by largest-remainder rounding of $M\pi_i$. Each cell has 1,000 independent binomial count samples, shared by the plug-in estimate and mixture width. For $Y=\sqrt M(\widehat R-R)$, the variance's Monte Carlo standard error is $\sqrt{(\widehat\mu_4-\widehat\mu_2^2)/r}$, with centered empirical moments and sample-variance denominator $r-1$. The limiting constants are
\begin{center}
\begin{tabular}{lrr}
\toprule
Shares & Width constant & Variance constant\\
\midrule
Uniform & 3.36977 & .836759\\
$\pi^{\rm rect}$ & 3.24778 & .722432\\
$\pi^{\rm var}$ & 3.27450 & .709708\\
\bottomrule
\end{tabular}
\end{center}
At $M=10^6$, variance divided by its limit is $.9486$, $1.0031$, and $1.0338$, respectively; under $\pi^{\rm rect}$, width divided by its leading term has median $1.2533$. These checks use deterministic designs, not the greedy rule.

The greedy-share check uses the same $N$, $T$, and probability vector as the deterministic allocation check, with 40 independent Bernoulli stream replicates. Each unit receives 16 initial observations, followed by 16-draw blocks chosen by \eqref{eq:gain}. We record shares at budgets 1,024, 2,048, 4,096, 8,192, 16,384, 32,768, and 65,536. The limiting reference is $\pi^{\rm rect}=(.23541,.32040,.31492,.12927)$. The median sum of absolute share differences is $.08313$ at the first budget and $.00964$ at the last. All pilot and subsequent draws count toward each budget.

\begin{figure}[H]
\centering
\includegraphics[width=\textwidth]{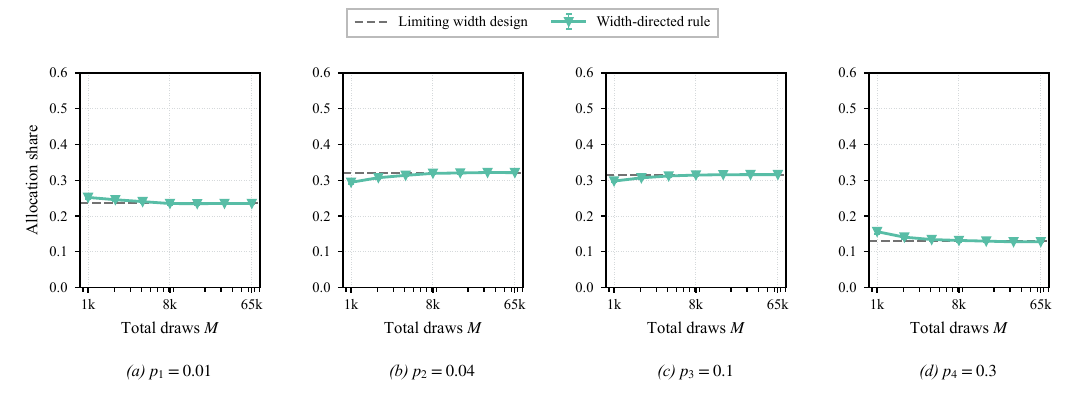}
\caption{Finite-budget allocation shares of the width-directed rule at $N=8$ and $p=(.01,.04,.1,.3)$. Each panel corresponds to one unit. Curves are mean shares over 40 independent streams, with bars of $1.96$ Monte Carlo standard errors; dashed lines give the limiting taskwise-width design. These are observations at the displayed budgets, separate from the deterministic-design checks of Propositions~\ref{prop:oracle} and \ref{prop:scalar}.}
\label{fig:greedy}
\end{figure}

\subsection{Sequential coverage}

The coverage study uses $T=8$, $N=64$, $\alpha=.05$, four initial draws per unit, and 16-draw blocks. The eight probability vectors are
\[
\begin{aligned}
&(0,\ldots,0),\quad (1,\ldots,1),\quad (10^{-4},.8,.8,.8,.8,.8,.8,.8),\\
&(1/64,\ldots,1/64),\quad (0,0,0,0,10^{-4},.01,.1,.9),\\
&(.002,.01,.025,.05,.1,.2,.6,.99),\\
&(0,0,0,0,10^{-7},10^{-6},10^{-5},10^{-4}),\\
&(0,.01,.03,.08,.15,.3,.7,1).
\end{aligned}
\]

Each vector has 250 independent replicates, with paired streams across the four policies. Inclusion is checked jointly at budgets 128, 256, 512, 1,024, and 2,048, and at the first checkpoint with width at most $.2$; the final checkpoint is used if the threshold is not reached. All 32 profile--policy combinations have zero exclusions. Their simultaneous one-sided 95\% Monte Carlo upper bound is $1-(.05/32)^{1/250}=.02552$. This measures inclusion at the stated checkpoints and stopping rule.

\begin{figure}[p]
\centering
\includegraphics[width=\textwidth]{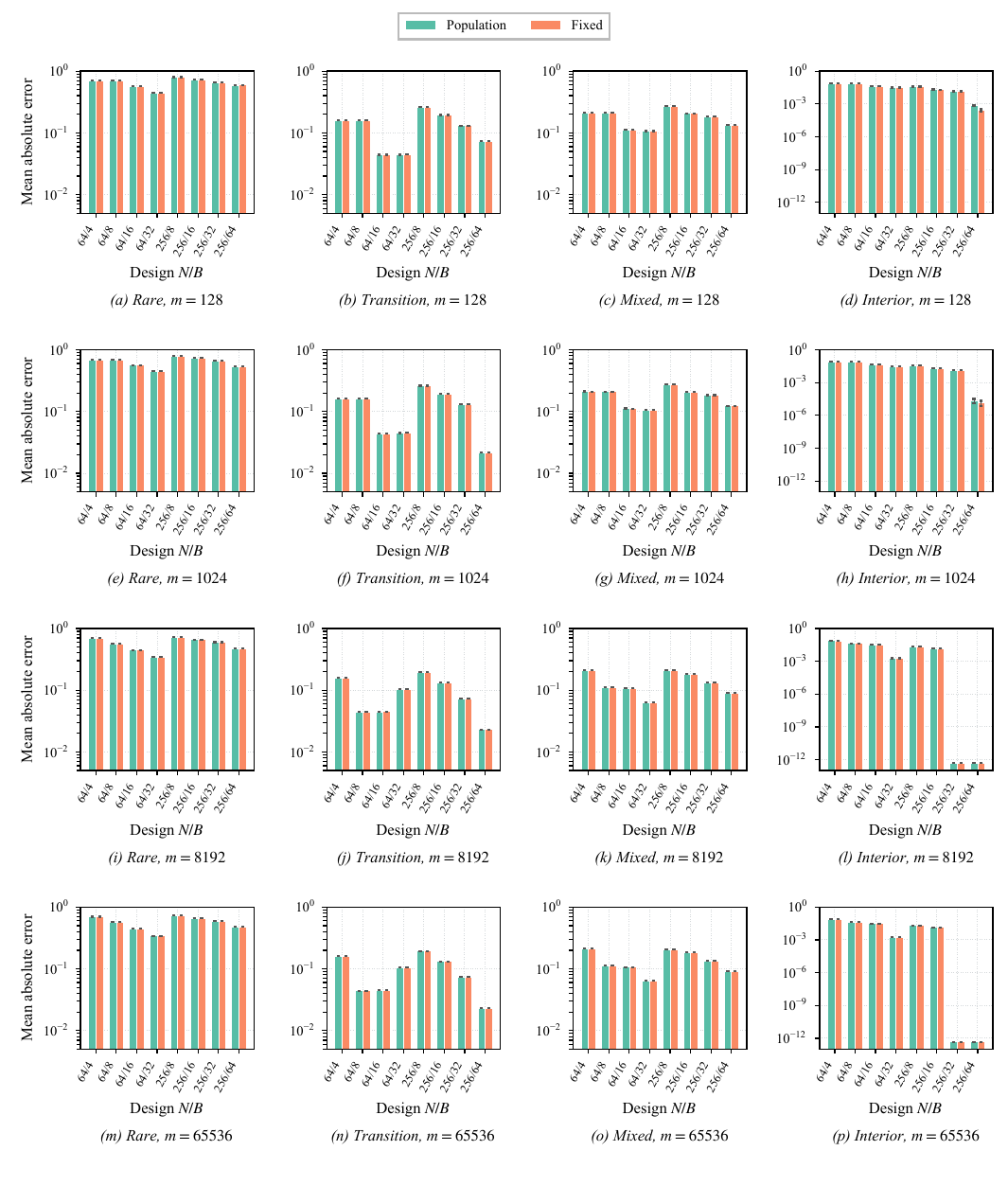}
\caption{All 256 estimation cells. Columns give the four probability laws and rows the number of units $m$. Each panel compares population and fixed-bank sampling across eight designs $N/B$, with 1,000 replicates per bar; whiskers are $1.96$ Monte Carlo standard errors. All vertical axes are logarithmic, with a wider range in the interior column. Degrees are fixed by the prescribed rule, not selected from these errors.}
\label{fig:all-designs}
\end{figure}

\section{Model evaluation}\label{app:model-evaluation}

\subsection{Experimental setup}

After an $h$-outcome block, only the selected unit's $h+1$ candidate widths need updating. Scanning $T$ units costs $O(T+hr)$, initialization $O(Thr)$, and memory $O(T)$, where $r$ is the scalar root-solve cost.

Each task starts with 16 outcomes, followed by 16-outcome blocks. The four policies are defined in the main text; a task is eligible only if its next block is available. Jeffreys prediction supplies the variance- and width-reduction scores. All task choices use only previously revealed outcomes.

The public-profile simulations use the Monkey Business correctness arrays. Tasks with at least 10,000 outcomes are retained, and the first 10,000 determine the empirical success probability $\widetilde p_i$. Independent Bernoulli streams are then generated at these probabilities; policies reveal prefixes of the same task stream within each replicate. The reference is $T^{-1}\sum_i(1-\widetilde p_i)^{1000}$. We use $\alpha=.05$ and budgets 4,096, 8,192, 16,384, and 32,768. GSM8K/70B and MATH/70B have 100 paired replicates; GSM8K/8B and CodeContests/70B have 50. For the median paired width difference, percentile intervals use 2,000 bootstrap resamples of the replicate-level differences. The simulations treat the empirical probabilities $\widetilde p_i$ as fixed.

The public correctness arrays and GSM8K data are distributed under MIT licenses; Qwen2.5-3B-Instruct uses the Qwen Research License. Simulations run on an Apple M4 CPU. Model generations use one NVIDIA RTX 4090 with float16 inference and tensor parallel size one.

Fresh Qwen2.5-3B-Instruct generations use GSM8K test rows 9--136 (A, two generation seeds) and 137--264 (B, one seed), in test-set order. Each run has $T=128$, $N=1000$, $\alpha=.05$, 16 initial draws per task, 16-draw blocks, and 8,192 completions per policy, with shared task prefixes. Temperature is $0.7$, top-$p=0.95$, and the output limit is 512 tokens. The system prompt requests \texttt{\#\#\#\# <number>} as the final line. Scoring compares the last such marker with the gold answer; missing markers count as incorrect.

The three runs use 15,168, 15,008, and 15,760 distinct completions across the four policies; 15,059, 14,901, and 15,736 have parsable numeric answers, respectively. The runs compare precision through interval width. Their true task success probabilities remain unobserved. The interval endpoints use floating-point root inversion.

\begin{table}[t]
\caption{Median numerically computed widths of simultaneous 95\% intervals at 8,192 generations. Policies use paired streams within each replicate; profiles use 50 or 100 replicates.}
\label{tab:allocation}
\centering
\scriptsize
\setlength{\tabcolsep}{2pt}
\begin{tabular}{lrrrr}
\toprule
Profile & Uniform & Hardest & Variance & Width \\
\midrule
GSM8K / 70B & .00787 & \textbf{.00712} & .00738 & .00712 \\
GSM8K / 8B & .02005 & .00184 & .01946 & \textbf{.000723} \\
MATH / 70B & .20268 & .31826 & .31826 & \textbf{.11420} \\
CodeContests / 70B & .85771 & .88452 & .88452 & \textbf{.81873} \\
\bottomrule
\end{tabular}
\end{table}

Table~\ref{tab:allocation} reports the four main profiles. At 8,192 generations, width-directed allocation is narrower than uniform in every paired replicate. MATH/70B shows the largest median paired gain, from $0.203$ to $0.114$; CodeContests remains broad at $0.819$. Hardest-first is marginally narrower than width-directed allocation on GSM8K/70B. On MATH/70B, hardest-first and posterior-variance allocation leave at least half the tasks at the initial depth of 16 while assigning a median maximum depth of 992. Appendix~\ref{app:model-evaluation} contains the budget curves, paired bootstrap intervals, three further profiles and block-size checks. All simulated intervals contain their declared probability-vector references.

\begin{figure}[H]
\centering
\includegraphics[width=\textwidth]{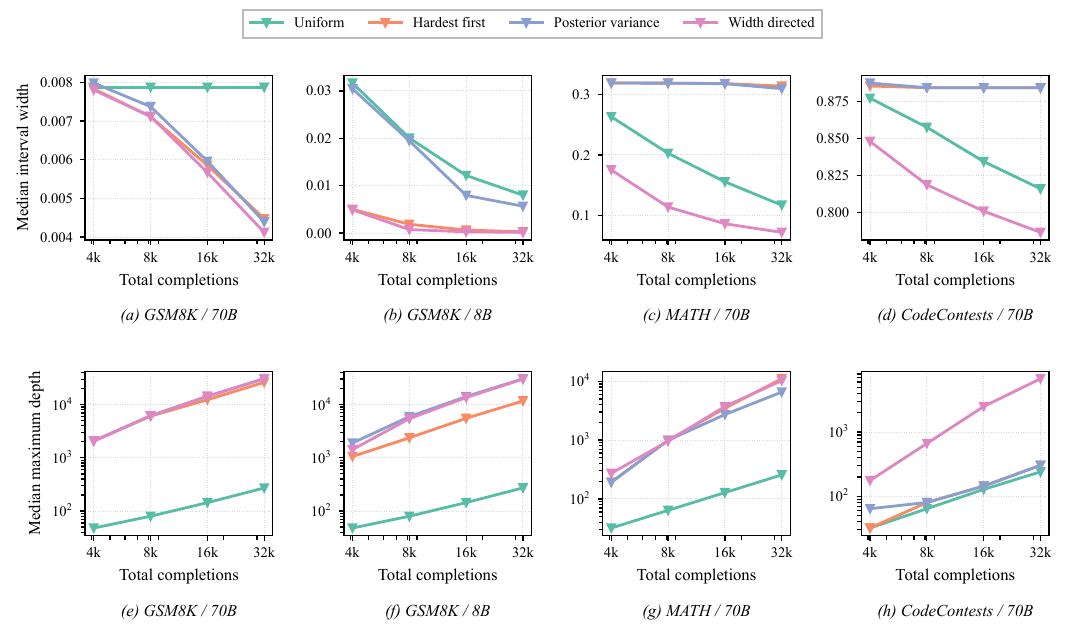}
\caption{Precision and allocation concentration in four public profiles. The top row gives median widths of simultaneous 95\% intervals; the bottom row gives the median largest per-task depth. Each profile uses the same paired simulations in both rows: 100 replicates for GSM8K/70B and MATH/70B, 50 otherwise. The uniform GSM8K/70B width plateaus near $1/T$, consistent with an unresolved task having 13 successes in 10,000 source outcomes.}
\label{fig:allocation}
\end{figure}

\subsection{Additional results}

Three further configurations are MATH/Llama-3-8B-Instruct, CodeContests/Llama-3-8B-Instruct, and MiniF2F-MATH/Llama-3-70B-Instruct. All use the same public release, policy settings, 50 paired replicates, and an 8,192-generation budget. These post hoc comparisons use the released correctness arrays for additional model or task-set configurations.

\begin{table}[!htbp]
\caption{Additional 95\% interval-width checks at 8,192 generations. Each row uses 50 paired simulations; the last column is the percentile bootstrap interval for the median paired uniform-minus-width-directed interval difference.}
\label{tab:additional}
\centering\scriptsize
\setlength{\tabcolsep}{2pt}
\begin{tabular}{lrrrr}
\toprule
Profile & Uniform & Hardest & Width & Paired gain 95\% \\
\midrule
MATH/8B & .3463 & .4989 & .2676 & [.0690,.0802] \\
Code/8B & .9554 & .9668 & .9361 & [.0183,.0224] \\
MiniF2F/70B & .6343 & .6985 & .5959 & [.0352,.0411] \\
\bottomrule
\end{tabular}
\end{table}

The width-directed interval is lower than uniform in all 50 paired replicates of each configuration. Posterior-variance allocation has median widths $0.4989$, $0.9668$, and $0.6985$ in the listed order. The empirical-frequency failure references are $0.0673$, $0.8368$, and $0.5264$, respectively; every simulated interval contained its reference. The CodeContests/8B and MiniF2F/70B intervals remain too wide to support a precise pass@1000 report at this budget.

The post hoc block-size check uses 16 initial draws per task, $N=1000$, and 50 paired streams per setting. Budgets are 8,192 for MATH/70B and 8,176 for the 127 GSM8K/8B tasks, aligned with all three block sizes. Width-directed allocation is narrower than uniform in all paired replicates (Table~\ref{tab:batch}).

\begin{table}[!htbp]
\caption{Post hoc block-size sensitivity: median widths over 50 paired replicates per setting.}
\label{tab:batch}
\centering\small
\begin{tabular}{rrrrr}
\toprule
& \multicolumn{2}{c}{MATH/70B} & \multicolumn{2}{c}{GSM8K/8B}\\
Block & Uniform & Width & Uniform & Width\\
\midrule
8 & .2071 & .1217 & .01675 & .000757\\
16 & .2071 & .1178 & .01675 & .000779\\
32 & .2161 & .1139 & .01750 & .000830\\
\bottomrule
\end{tabular}
\end{table}

\subsection{Direct-score comparison}

The fixed-task target can also be observed directly without estimating every $p_i$. For each episode choose a task using independent uniform randomization with replacement, generate fresh outcomes until the first success or $N$ failures, and record the all-failure indicator $Z$. Conditional on the episode-start history, $Z$ is Bernoulli with mean $R_N^{\rm fix}$. A Jeffreys beta-mixture confidence sequence for these episode scores covers the scalar target at every completed-episode index. It also covers at a generation-budget checkpoint: an unfinished episode is paid but supplies no score, and simultaneous inclusion applies at the random completed-episode count. First-success stopping changes the realized cost, not the score. Its conditional mean cost on task $i$ is $\sum_{k=0}^{N-1}(1-p_i)^k$, which can be far below $N$ on easy tasks.

The direct-score comparison uses 40 paired replicates per configuration, with the same empirical probabilities, $N=1000$, $\alpha=.05$, and generation budgets. Taskwise policies use 16 initial draws per task; direct scoring begins with its first episode. Every attempt counts toward the budget, including unfinished episodes. The procedures use prefixes of the same task streams within each replicate. Table~\ref{tab:direct-score} is a separate comparison from the 50- and 100-replicate allocation study.

\begin{figure}[tbp]
\centering
\includegraphics[width=\textwidth]{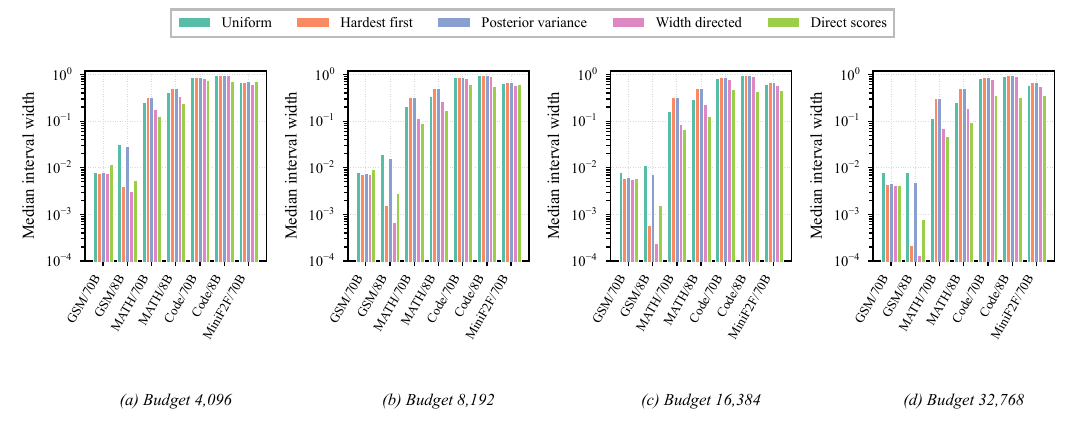}
\caption{The separate direct-score comparison over four generation budgets and seven task--model profiles. Bars are median interval widths over 40 paired replicates at nominal 95\% coverage, on a shared logarithmic scale. Every generated attempt is charged, including unfinished direct-score episodes.}
\label{fig:profiles}
\end{figure}

\begin{table}[!htbp]
\caption{Separate paired comparison at 8,192 generated attempts: 40 replicates per configuration, nominal 95\% coverage, median computed interval width. Width rankings depend on the task--model profile.}
\label{tab:direct-score}
\centering\small
\begin{tabular}{lrrrrr}
\toprule
Profile & Uniform & Hardest & Variance & Width-directed & Direct \\
\midrule
GSM8K/70B & .007874 & .007232 & .007713 & .007235 & .009174 \\
GSM8K/8B & .019499 & .001549 & .015775 & .000675 & .002868 \\
MATH/70B & .209085 & .322116 & .322116 & .118389 & .088243 \\
Code/70B & .854295 & .886686 & .886686 & .820076 & .614970 \\
MATH/8B & .348455 & .500256 & .500256 & .267133 & .172228 \\
Code/8B & .955222 & .966616 & .966616 & .935951 & .556674 \\
MiniF2F/70B & .635544 & .699591 & .699591 & .594456 & .609926 \\
\bottomrule
\end{tabular}
\end{table}

At 8,192 attempts, direct scoring gives narrower intervals on both MATH and CodeContests configurations; the width-directed rectangle is narrower on both GSM8K configurations and on MiniF2F. At 32,768 attempts, direct-score medians on MATH/70B and Code/70B are $.04723$ and $.35920$, versus $.07099$ and $.78983$ for the rectangle. The two approaches offer complementary ways to measure the same scalar target.

\section{Numerical computations}\label{app:numerical}

\subsection{Population intervals}

For a planned design, the degree-elevation bound gives the linear program
\[
\min_{a,t,L,U}\ t+\eta_m(U-L)
\quad\text{subject to}\quad
|v_k-\mathbf1\{k=0\}|\le t,\quad L\le a_c\le U,\quad t\ge0,
\]
with constraints for every $k$ and $c$. The proposed coefficients are rounded to rational numbers and the radius is recalculated for those coefficients. A rational upper bound on $\eta_m$ follows by writing $2/\alpha=2^ky$, $1\le y<2$, and bounding the logarithms with
\[
0\le\log y-2\sum_{j=0}^{J-1}\frac{z^{2j+1}}{2j+1}
\le\frac{2z^{2J+1}}{(2J+1)(1-z^2)},\qquad z=\frac{y-1}{y+1}.
\]
An upward square-root bound gives the sampling term. The constant polynomial $a_c=1/2$ is used if its radius is smaller.

The degree-elevation bound is conservative. At $N=1000$, the verified optimized radius is $0.5$ for $B=16,m=128$ and $0.497384$ for $B=32,m=8192$, both at $\alpha=.05$. The sampling term and the degree-elevation approximation bound account for these broad intervals. The identification error $E_B(g_N)$ describes the remaining ambiguity when the count law is known exactly.

\subsection{Count-law intervals}

For $B,m\ge1$ and $\alpha\in(0,1)$, let $q,\widehat q$ be the true and empirical laws of $m$ independent, identically distributed depth-$B$ counts, with cumulative distribution functions $H,\widehat H$. Put $P_a=\sum_ca_cb_{c,B}$, $\eta_m=\sqrt{\log(2/\alpha)/(2m)}$, and $V(a)=\sum_{j<B}|a_j-a_{j+1}|$. The Dvoretzky--Kiefer--Wolfowitz (DKW) inequality gives an event $\mathcal E$ of probability at least $1-\alpha$ on which, simultaneously for all $a$ \citep{dkw1956,massart1990},
\[
|\widehat q^\top a-q^\top a|
=\left|\sum_{j<B}(a_j-a_{j+1})(\widehat H(j)-H(j))\right|
\le\eta_mV(a).
\]
Consequently,
\[
L_* =\sup_{P_a\le g_N}(\widehat q^\top a-\eta_m V(a)),\qquad
U_* =\inf_{P_a\ge g_N}(\widehat q^\top a+\eta_m V(a)),\qquad
\mathcal E\Longrightarrow0\le L_*\le R_N(F)\le U_*\le1.
\]
The inequalities follow by integrating the polynomial envelopes and using the feasible constants $0,1$. Outside $\mathcal E$, the objectives can be unbounded; nonfinite or unordered endpoints are replaced by $[0,1]$.

On the 1,001-point quadratic grid, let $r_j$ bound the distance to a nearest node $p_j$ and $L_j$ bound $|g_N'|$ on that cell. With $G=B\max_c|a_{c+1}-a_c|\ge\|P_a'\|_\infty$,
\[
P_a(p_j)-g_N(p_j)\ge r_j(G+L_j)
\ \Longrightarrow\ P_a(p)\ge P_a(p_j)-r_jG\ge g_N(p_j)+r_jL_j\ge g_N(p).
\]
Reverse signs for lower envelopes. A common coefficient shift corrects residual violations without changing $V(a)$. Numerical feasibility is evaluated in floating-point arithmetic.

At $N=1000$, $B=16$, and $m=128$ independently resampled tasks, the median widths over 20 replicates are as follows. The comparator is the exact Clopper--Pearson/Jensen construction of \citet{singh2026}, based on binomial confidence limits \citep{clopper1934}, which uses only the zero-count category.

\begin{table}[!htbp]
\caption{Median pooled-task interval widths at nominal 95\% coverage. The zero-count comparator gives narrower intervals in these four profiles.}
\label{tab:pooled}
\centering\small
\begin{tabular}{lrr}
\toprule
Profile & Full-count DKW & CP/Jensen \\
\midrule
GSM8K/70B & .134 & .0428 \\
GSM8K/8B & .153 & .0611 \\
MATH/70B & .333 & .283 \\
CodeContests/70B & .965 & .902 \\
\bottomrule
\end{tabular}
\end{table}

All 20 simulated intervals per profile contained the empirical-mixing reference, a finite-sample inclusion check. At total budget 8,192, the full-count method's median widths across $B=(8,16,32,64)$ are $(.058,.073,.097,.131)$ on GSM8K/70B and $(.305,.261,.242,.253)$ on MATH/70B; the respective numbers of independently sampled tasks are $(1024,512,256,128)$. The CP/Jensen comparator is narrower throughout these depth studies. The pooled-task experiment targets the mixing-population average under independent task sampling. The fixed-task adaptive experiment targets a specified labeled benchmark.

For the pooled experiment, the empirical mixing distribution places equal mass on the public task probabilities $p_i=c_i/10000$. Each replicate samples tasks with replacement and draws independent Binomial$(B,p_i)$ counts; its reference is the average of $(1-p_i)^{1000}$ over source tasks. GSM8K, MATH, and CodeContests have 127, 128, and 140 tasks, respectively. The comparison uses 20 replicates for each $B\in\{8,16,32,64\}$ and $m\in\{128,512,2048\}$. The fixed-budget comparison uses 100 replicates per design, $M=8192$, and $m=M/B$.